\documentclass[letterpaper]{article}
\usepackage{preprint,times}
\usepackage[T1]{fontenc}
\usepackage{amsmath,amssymb}
\usepackage{enumitem,graphicx,booktabs,threeparttable}
\usepackage{tcolorbox}
\tcbuselibrary{listings,skins,breakable}
\usepackage[hidelinks]{hyperref}
\hypersetup{
    pdftitle={Self-Improving Skills from Failure: Learning to Recover, Remember, and Evolve},
    pdfauthor={Wenhao Dong, Huashuo Lei, Yudi Zhang, Xiao-Ping Zhang}
}

\newtcblisting{spireprompt}[1]{
    listing only,
    breakable,
    enhanced,
    colback=black!1,
    colframe=black!35,
    colbacktitle=black!5,
    coltitle=black,
    boxrule=0.45pt,
    arc=0.8mm,
    left=1.5mm,
    right=1.5mm,
    top=1.2mm,
    bottom=1.2mm,
    before skip=6pt,
    after skip=6pt,
    title={#1},
    fonttitle=\bfseries\small,
    listing options={
        basicstyle=\ttfamily\footnotesize,
        breaklines=true,
        columns=fullflexible,
        keepspaces=true,
        showstringspaces=false
    }
}

\newtcolorbox{spirecase}[1]{
    breakable,
    enhanced,
    colback=black!1,
    colframe=black!35,
    colbacktitle=black!5,
    coltitle=black,
    boxrule=0.45pt,
    arc=0.8mm,
    left=2mm,
    right=2mm,
    top=1.5mm,
    bottom=1.5mm,
    before skip=6pt,
    after skip=6pt,
    title={#1},
    fonttitle=\bfseries\small,
    fontupper=\small
}

\title{Self-Improving Skills from Failure: Learning to Recover, Remember, and Evolve}

\author{
Wenhao Dong\textsuperscript{1,}\thanks{Equal contribution.\protect\newline
\hspace*{1.8em}This manuscript is a work in progress and is subject to revision.}
\quad
Huashuo Lei\textsuperscript{2,}\footnotemark[1]
\quad
Yudi Zhang\textsuperscript{3,}\thanks{\fontsize{8.7}{10}\selectfont Corresponding authors:
\texttt{Y.Zhang-50@tudelft.nl},
\texttt{xiaoping.zhang@sz.tsinghua.edu.cn}.}
\quad
Xiao-Ping Zhang\textsuperscript{1,}\footnotemark[2]
\\[3pt]
{\normalfont
\textsuperscript{1}SIGS, Tsinghua University}
\\
{\normalfont
\textsuperscript{2}The Hong Kong University of Science and Technology (Guangzhou)}
\\
{\normalfont
\textsuperscript{3}Eindhoven University of Technology}
\\[4pt]
{\normalfont\texttt{dongwh24@mails.tsinghua.edu.cn}}
\\[2pt]
{\normalfont Code available at \url{https://github.com/win521424/SPIRE}}
}

\begin{document}

\maketitle

\begin{abstract}
Agent frameworks increasingly package procedural knowledge as reusable
\emph{skills} that agents select from a library and execute on demand.
Yet even a correctly selected skill can be misapplied.
A successful retry can reveal when to switch skills or how to apply
the same skill more effectively. The final reward alone obscures this
distinction.
We introduce \textbf{SPIRE} (\textbf{S}kill and \textbf{P}olicy
\textbf{I}mprovement from \textbf{R}ecovery \textbf{E}xperience), a framework
that uses the same recovery experience to revise skills and train the
agent's policy.
SPIRE records reusable cases, refines skill descriptions after selection
errors, and revises instructions to address execution errors.
It uses skill labels and verifier feedback to assign credit separately
to selection, reflection, and each execution attempt.
With Qwen3-4B, SPIRE achieves $95.1\%$ Skill Hit, $92.2\%$ Task Success,
and $88.0\%$ Joint Success across four in-distribution task families,
along with $35.4\%$ average Task Success on two out-of-distribution
benchmarks. In a separate transfer study, the frozen skill and case
libraries improve Skill Hit for all seven models tested without further training.
\end{abstract}

\section{Introduction}
For an agent that draws on a library of reusable \emph{skills}, success
depends on how well its policy selects and applies those skills.
To support reasoning, tool use, and interaction with the
environment~\citep{yao2023react,schick2023toolformer}, agents built on
large language models (LLMs) retrieve procedural knowledge from such
libraries on demand~\citep{li2026skillgate,shi2026skill1,xia2026skillrl}.
An agent may overlook a useful skill if its description omits a relevant
use case. Even when the agent selects an appropriate skill, it may
misinterpret an instruction or apply a procedure outside its intended scope.
A failed attempt alone offers little guidance about what to change in the
skill or in the policy.

Comparing a failed attempt with a retry can help distinguish a poor
choice of skill from an error in execution.
Reflexion~\citep{shinn2023reflexion} and PivoARL~\citep{guo2026pivoarl}
use feedback to guide subsequent attempts, while ExpeL~\citep{zhao2024expel}
distills reusable insights from past experience.
SkillGate~\citep{li2026skillgate} assigns credit to skill selection,
SkillRL~\citep{xia2026skillrl} jointly improves the policy and its skill
library, and SkillRevise~\citep{liu2026skillrevise} revises skills using
execution evidence.
Building on these studies, we focus on what the agent changes during
recovery. A successful switch can reveal when to select a
previously overlooked skill. A successful retry with the same skill can
show how to avoid a mistake in its application.
We ask how this \emph{recovery experience} can improve both the
skills available on future tasks and the policy that uses them.

Learning from recovery requires deciding which parts of a skill to
revise and which policy decisions to reinforce.
The agent reads a skill's description before selection and its instructions
only after selection. A clearer description can help the agent find
an overlooked skill, whereas a warning alongside a procedural step can
help the agent avoid repeating an execution error.
For the policy, the challenge is to assign credit across decisions.
Suppose the agent selects an appropriate skill, misapplies it, and
succeeds on a second attempt. Applying a single trajectory advantage
to every token gives the failed execution and its repair the same credit.
Conversely, an agent may switch to a more appropriate skill and still
answer incorrectly. The final outcome then conceals the improvement in
selection.

To address both challenges, we introduce \textbf{S}kill and \textbf{P}olicy
\textbf{I}mprovement from \textbf{R}ecovery \textbf{E}xperience
(\textbf{SPIRE}), a framework that uses the same rollouts to guide
skill revision and assign credit to individual policy decisions.
After a failed execution, the agent reflects on the error and decides
whether to keep the selected skills or replace them before retrying.
SPIRE summarizes each group of rollouts for the same task in a case
card that the agent can retrieve on later tasks.
It uses evidence of selection errors to revise skill descriptions and
recurring execution errors to refine skill instructions.
To train the policy, SPIRE uses skill labels and verifier outcomes to
assign credit to the tokens generated during skill selection, reflection,
and each execution attempt.
We evaluate SPIRE on four in-distribution (ID) task families and three
out-of-distribution (OOD) benchmarks. On ID tasks, SPIRE achieves
$95.1\%$ Skill Hit, $92.2\%$ Task Success, and $88.0\%$ Joint Success
with Qwen3-4B.
SPIRE also achieves the highest mean Task Success across BigCodeBench
and SkillEval with both Qwen3-4B~($35.4\%$) and Llama-3.1-8B~($19.4\%$).
We make three contributions.
\begin{itemize}[
    topsep=2pt,
    itemsep=1pt,
    parsep=0pt,
    partopsep=0pt
]
    \item We introduce \textbf{SPIRE}, a framework that uses the same
    recovery experience to revise skills and train the policy. It records
    reusable cases and uses selection and execution outcomes to decide
    which part of a skill to revise.

    \item SPIRE's \textbf{stage-aware credit assignment} scores
    \textsc{keep} by retry success and \textsc{replace} by the change in
    selection quality. It computes separate advantages for the first
    execution and the retry.

    \item We evaluate SPIRE on two backbones across seven task settings.
    Controlled ablations examine how memory and skill revision interact.
    In a separate transfer study, the frozen libraries improve initial
    skill selection for all seven models tested.
\end{itemize}

\section{Related Work}
\label{sec:related_work}
We review how language agents acquire and use skills and how they learn
from earlier attempts.

\noindent\textbf{Skill-augmented agents.}
LLM agents increasingly use reusable skills to store procedural knowledge and
support complex decision making.
Voyager~\citep{wang2024voyager} maintains an ever-growing library of executable
skills acquired through interaction, while SAGE~\citep{wang2026sage}
incorporates skill generation and utilization into reinforcement learning.
SkillGate~\citep{li2026skillgate} addresses credit assignment for in-policy
skill selection, and Skill1~\citep{shi2026skill1} jointly optimizes skill
selection, utilization, and distillation.
SkillRL~\citep{xia2026skillrl} jointly updates a skill library and the
agent policy.
Skill-R1~\citep{vishe2026skillr1} performs recurrent skill optimization from
verified rollout outcomes, while SkillRevise~\citep{liu2026skillrevise}
iteratively revises skills from execution evidence.
SPIRE uses the agent's choice of skills before and after a failed attempt
to guide revision. A successful switch can identify a skill whose
description needs clarification, while repeated errors with the same
skill can reveal a gap in its instructions.

\noindent\textbf{Learning from failure and experience.}
A related line of work improves language agents by exploiting feedback and
experience from previous attempts.
Self-Refine~\citep{madaan2023selfrefine} iteratively improves outputs through
self-generated feedback, while Reflexion~\citep{shinn2023reflexion} converts
feedback into verbal reflections stored in episodic memory.
ExpeL~\citep{zhao2024expel} distills reusable insights from past task
experience, and Agent Workflow Memory~\citep{wang2025awm} induces reusable
workflows from agent trajectories to guide subsequent interactions.
PivoARL~\citep{guo2026pivoarl} uses structured reflection to identify pivotal
errors and performs local retry from the corresponding states.
To distinguish predictions with the same binary outcome,
MARPO~\citep{dong2026marpo} shapes classification rewards using the
likelihood margin between the correct label and its strongest competitor.
SPIRE retains evidence from both successful and unsuccessful retries.
It uses the initial choice, the recovery decision, and the two execution
outcomes to guide later tasks and assign credit to the policy's decisions.

\clearpage
\section{Preliminaries}
\label{sec:preliminaries}
We first describe how the agent selects and executes skills. We then
introduce Group Relative Policy Optimization (GRPO), which SPIRE uses
to train the policy.
\paragraph{Skill-Augmented LLM Agents.}
We consider a task $x\sim\mathcal{D}$ and a reusable skill library
$\mathcal{S}=\{s_1,\ldots,s_M\}$.
Following prior work~\citep{li2026skillgate,shi2026skill1,xia2026skillrl},
each skill is represented as
$s=(\mathrm{id}(s),\mathrm{desc}(s),\mathrm{body}(s))$.
A retriever produces a task-specific candidate set
$\mathcal{C}_x=\operatorname{Retrieve}(x,\mathcal{S})$ with
$|\mathcal{C}_x|=K$.
The policy $\pi_\theta$ selects
$\hat{\mathcal{S}}_x\subseteq\mathcal{C}_x$ from skill identifiers and
descriptions, after which the corresponding skill bodies are revealed for
execution.
Let $\mathcal{G}_x\subseteq\mathcal{S}$ denote the ground-truth skill set and
$\mathcal{V}(x,y)\in\{0,1\}$ the verifier for output $y$.
In our main experiments, we set $K=16$ and include all annotated skills in
the catalog, i.e., $\mathcal{G}_x\subseteq\mathcal{C}_x$.
In Section~\ref{sec:spire_judge}, we relax this assumption and train without
ground-truth skill annotations.
We evaluate skill selection and task execution separately using the
annotated skills and the verifier, respectively.

\paragraph{Group Relative Policy Optimization.}
We build on Group Relative Policy Optimization
(GRPO)~\citep{shao2024deepseekmath}.
For each task $x$, GRPO samples $G$ trajectories
$\{\tau_i\}_{i=1}^{G}$ with rewards $R_i$ and computes
$A_i=(R_i-\mu_R)/(\sigma_R+\epsilon)$,
where $\mu_R$ and $\sigma_R$ are the group reward mean and standard deviation.
Let
$\rho_{i,t}=
\pi_\theta(y_{i,t}\mid y_{i,<t})/
\pi_{\mathrm{old}}(y_{i,t}\mid y_{i,<t})$.
GRPO optimizes
\begin{equation}
\mathcal{L}_{\mathrm{GRPO}}
=
-\mathbb{E}_{i,t}
\left[
\min\left(
\rho_{i,t}A_i,\,
\operatorname{clip}
(\rho_{i,t},1-\epsilon_{\mathrm{lo}},1+\epsilon_{\mathrm{hi}})A_i
\right)
\right]
+\beta\mathcal{L}_{\mathrm{KL}} .
\label{eq:grpo}
\end{equation}

SPIRE retains this clipped objective and computes separate advantages for
selection, the first execution, reflection, and the retry.
Section~\ref{sec:credit} describes how we assign these advantages to the
corresponding tokens.

\section{Methodology}
\label{sec:methodology}

\begin{figure}[t]
  \centering
  \includegraphics[width=\linewidth]{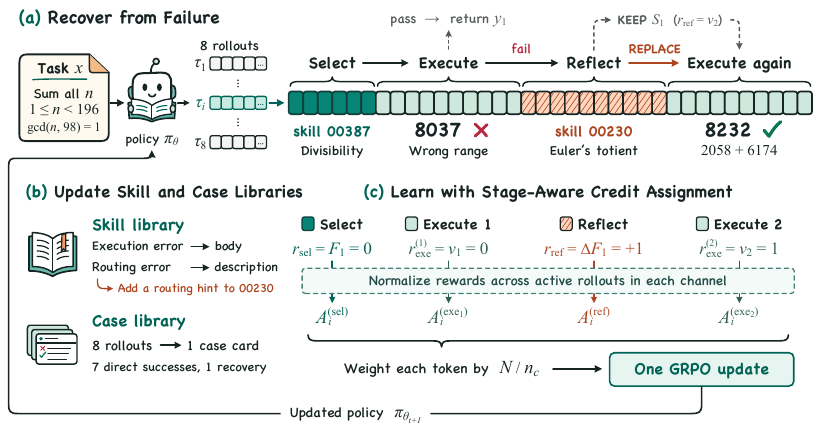}
  \caption{How SPIRE learns from recovery. \textbf{(a)} Rollout $\tau_i$
  follows the solid arrows. After the verifier rejects $8037$, the agent switches
  skills and obtains $8232$. \textbf{(b)} SPIRE revises the description of skill
  \texttt{00230} and summarizes all eight rollouts in one case card.
  \textbf{(c)} Colors link the generated tokens to their reward channels.
  The two executions share a color but receive separate advantages.}
  \label{fig:spire}
\end{figure}

In SPIRE, \emph{recovery experience} comprises the failed attempt,
the agent's diagnosis, its decision to keep or replace the selected
skills, and the retry, whether it succeeds or fails.
Figure~\ref{fig:spire} follows one such rollout $\tau_i$ on a TheoremQA
problem. All eight rollouts initially miss the annotated skill, yet seven
solve the problem on their first attempt.

At iteration $t$, policy $\pi_{\theta_t}$ samples $G=8$ rollouts per task $x$
using the Skill Library $\mathcal{S}_t$ and Case Library $\mathcal{M}_t$.
We use both direct successes and recovery attempts to update the
libraries and compute the policy gradient.

\subsection{Recover from Failure}
\label{sec:agent}

The same policy performs all three stages in Figure~\ref{fig:spire}(a).
During \emph{Select}, it uses skill descriptions and routing cases to
choose $S_1$ from $\mathcal{C}_x=\mathrm{Retrieve}(x,\mathcal{S}_t)$.
During \emph{Execute}, it uses the selected skill bodies and execution
cases to produce $y_1$. If the verifier accepts $y_1$ ($v_1=1$), the
agent returns it and the episode ends.

On failure, the policy enters \emph{Reflect} and generates a diagnosis
and repair strategy $\xi$. The agent chooses either \textsc{keep} to
apply the same skills differently ($S_2=S_1$) or \textsc{replace} to switch
skills ($S_2\ne S_1$). During training, both actions lead to exactly one retry
conditioned on $y_1$ and $\xi$.

We write $\mathcal{R}_x$ for the cases retrieved from $\mathcal{M}_t$ at each
stage, $a$ for the recovery action, and $\pi_\theta$ for the current policy.
\begin{equation}
\label{eq:interaction}
\begin{aligned}
 S_1 &\sim \pi_\theta(\cdot\mid x,\mathcal{C}_x,\mathcal{R}_x),\quad
 y_1\sim \pi_\theta(\cdot\mid x,\mathrm{body}(S_1),\mathcal{R}_x), && v_1=\mathcal{V}(x,y_1),\\
 (\xi,a,S_2)&\sim \pi_\theta(\cdot\mid x,\mathcal{C}_x,S_1,y_1,\mathcal{R}_x) &&\text{if }v_1=0,\\
 y_2&\sim \pi_\theta(\cdot\mid x,\mathrm{body}(S_2),\mathcal{R}_x,y_1,\xi),\quad v_2=\mathcal{V}(x,y_2) &&\text{if }v_1=0.
\end{aligned}
\end{equation}

The task in Figure~\ref{fig:spire}(a) asks for the sum of positive integers below $196$
that are coprime to $98$. The agent selects a divisibility skill (\texttt{00387})
and obtains $8037$ by applying a formula over the wrong range. After verification
fails, it recognizes that coprimality repeats every $98$ integers, switches to
Euler's totient skill (\texttt{00230}), and sums the two blocks to obtain
$2058+6174=8232$ (Appendix~\ref{app:case_study}).

\subsection{Update Skill and Case Libraries}
\label{sec:libraries}

The switch in $\tau_i$ guides a revision to one skill. SPIRE also
summarizes all eight rollouts in a case card (Figure~\ref{fig:spire}(b)).

\paragraph{Skill Library.}
The agent reads a skill's description before selection and its body
after selection. Routing errors therefore inform the description.
If the agent repeatedly overlooks an appropriate skill $s$ or recovers by
switching to it, we use this evidence $\mathcal{E}_{\mathrm{route}}(s)$
to clarify when to select $s$.

Execution errors inform the skill body. When the agent selects an appropriate
skill but misapplies it, we collect execution evidence $\mathcal{E}_{\mathrm{exe}}(s)$,
including failed retries after \textsc{keep}. The revised body explains how to
avoid the recurring error.

Let $\Delta d_s$ and $\Delta b_s$ denote the proposed description and body revisions.
The operator $\oplus$ applies the proposed changes to skill $s_t$.
\begin{equation}
\label{eq:skill-revision}
\begin{gathered}
 \Delta d_s = \mathrm{ReviseDesc}(s,\mathcal{E}_{\mathrm{route}}(s)), \qquad
 \Delta b_s = \mathrm{ReviseBody}(s,\mathcal{E}_{\mathrm{exe}}(s)),\\
 s_{t+1} = s_t \oplus (\Delta d_s,\Delta b_s).
\end{gathered}
\end{equation}
We store revisions as overlays to preserve the original skill and apply at most
one proposal per skill per cycle (Appendix~\ref{app:revisions}). In $\tau_i$, the agent succeeds after
switching to the previously overlooked skill \texttt{00230}. SPIRE adds a routing
hint to its description and leaves the body unchanged.

\paragraph{Case Library.}
For each rollout group on task $x$, we form a card $m_x=\mathrm{Case}(\{\tau_{x,i}\}_{i=1}^G)$
with the annotated skill IDs, routing statistics, execution outcomes, and available
strategies and diagnoses. We publish buffered cards periodically so that a rollout
group cannot retrieve its own card.

Both successful and failed cases can guide routing. For execution, SPIRE retrieves
only cases with a successful rollout that initially selected an annotated skill
(Appendix~\ref{app:cases}). Despite seven direct successes and one recovery,
the card in Figure~\ref{fig:spire}(b) qualifies only for routing because all eight
initial selections missed \texttt{00230}.

Both libraries remain frozen at evaluation. The policy can retrieve labeled
training cases. For the current task, it receives the required skill count
but does not see which candidates are annotated as correct.

\subsection{Learn with Stage-Aware Credit Assignment}
\label{sec:credit}

The rollouts that update the libraries also train the policy.
In Figure~\ref{fig:spire}, all eight final answers are correct. With only a
final reward, GRPO would assign zero advantage even to the tokens that
produced $8037$. SPIRE scores each span in Figure~\ref{fig:spire}(c) separately.

\paragraph{Decision rewards.}
Let $\mathcal{G}_x$ be the annotated skill set from Section~\ref{sec:preliminaries}
and $\Phi(S,\mathcal{G}_x)$ the set-level $F_1$ score.
During training, the rewards for \emph{Select} and \textsc{replace} use
$\mathcal{G}_x$. The rewards for both executions and \textsc{keep} depend only
on verifier outcomes.
\begin{equation}
\label{eq:rewards}
\begin{aligned}
 \Phi(S,\mathcal{G}_x)&=\frac{2|S\cap\mathcal{G}_x|}{|S|+|\mathcal{G}_x|},
 & r_{\mathrm{sel}}&=\Phi(S_1,\mathcal{G}_x),\\
 r_{\mathrm{exe}}^{(j)}&=\mathcal{V}(x,y_j),\quad j\in\{1,2\},
 & r_{\mathrm{ref}}&=\begin{cases}
 v_2, & a=\text{\textsc{keep}},\\
 \Phi(S_2,\mathcal{G}_x)-\Phi(S_1,\mathcal{G}_x), & a=\text{\textsc{replace}}.
 \end{cases}
\end{aligned}
\end{equation}
We set $\Phi=0$ when both sets are empty. With \textsc{keep}, the selected set
does not change. The change in $F_1$ would therefore be zero even for a successful
repair, so we reward \textsc{keep} with $v_2$. With \textsc{replace}, we reward
the change in $F_1$. A better selection thus earns a positive reward even if the
second execution fails. In $\tau_i$, the switch to \texttt{00230} raises $F_1$ from zero to one,
and the verifier accepts the second answer. The four spans in generation order
therefore receive the raw rewards
\[
 (r_{\mathrm{sel}},r_{\mathrm{exe}}^{(1)},r_{\mathrm{ref}},r_{\mathrm{exe}}^{(2)})
 = (0,0,+1,1).
\]

\paragraph{From rewards to token advantages.}
The three stages give rise to four advantage channels because SPIRE normalizes
the initial and recovery executions separately.
\[
 c\in\{\mathrm{sel},\mathrm{exe}_1,\mathrm{ref},\mathrm{exe}_2\}.
\]
For channel $c$, we compute the mean $\mu_c$ and standard deviation $\sigma_c$
of rewards $r_i^{(c)}$ over rollouts of the same task that reach $c$.
Only rollouts with $v_1=0$ enter the reflection and retry channels.
Let $\mathcal{T}_i^{(c)}$ index the tokens generated by rollout $i$ in channel $c$.
Across the training batch, $n_c$ counts these tokens and $N$ counts all generated
tokens. For each active channel, we compute
\begin{equation}
\label{eq:credit}
\begin{aligned}
 A_i^{(c)}&=\frac{r_i^{(c)}-\mu_c}{\sigma_c+\epsilon},
 & n_c&=\sum_i|\mathcal{T}_i^{(c)}|, & N&=\sum_c n_c,\\
 w_c&=\frac{N}{n_c},
 & \widetilde{A}_{i,t}&=w_c A_i^{(c)}, & t&\in\mathcal{T}_i^{(c)}.
\end{aligned}
\end{equation}
Here $\epsilon$ ensures numerical stability. The weight $N/n_c$ gives each
active channel the same total token weight $N$, so a long execution cannot
dominate by length alone.

A channel contributes zero advantage when its rewards have no variance.
In Figure~\ref{fig:spire}(c), all eight selections
score zero, and only $\tau_i$ reaches reflection and the retry. The selection,
reflection, and retry advantages are therefore zero for this group.
The initial execution channel still distinguishes the failed attempt from the
seven successful ones. In particular, the tokens that produced $8037$ receive
a negative advantage even though the final answer is correct.
Thus, in $\tau_i$, the switch guides the revision of skill \texttt{00230},
while the failed first execution supplies the learning signal for the policy.

\paragraph{Overall Learning Objective.}
SPIRE makes one GRPO update across all four channels. With
$\bar{\rho}_{i,t}$ denoting the clipped ratio in Equation~\eqref{eq:grpo}
and $\widetilde{A}_{i,t}$ given by Equation~\eqref{eq:credit}, we minimize
\begin{equation}
\label{eq:spire-objective}
\mathcal{L}_{\mathrm{SPIRE}}(\theta)
=-\frac{1}{N}\sum_{c:n_c>0}\sum_i\sum_{t\in\mathcal{T}_i^{(c)}}
\min\!\left(
  \rho_{i,t}\widetilde{A}_{i,t},\,
  \bar{\rho}_{i,t}\widetilde{A}_{i,t}
\right)
+\beta\mathcal{L}_{\mathrm{KL}}(\theta).
\end{equation}
Gradients update only the policy parameters $\theta$. SPIRE uses the same
rollouts to propose skill revisions and build case cards
(Section~\ref{sec:libraries}). At the end of each cycle, it applies the
selected revisions to the Skill Library and publishes the buffered cards
to the Case Library. On subsequent tasks, the updated policy uses skill
descriptions and routing cases to select skills, then consults the
selected skills' instructions and eligible execution cases.

\section{Experiments}
\label{sec:experiments}

We evaluate how SPIRE selects and applies skills. We then examine how
recovery shapes the policy and what the libraries retain for later tasks.
\subsection{Experimental Setup}
\label{sec:exp_setup}

\noindent\textbf{Benchmarks.}
We evaluate on seven task settings, including four in-distribution (ID) tasks
from SRA-Bench~\citep{su2026sra}:
\textsc{TheoremQA}~\citep{chen2023theoremqa},
\textsc{LogicBench}~\citep{parmar2024logicbench},
\textsc{MedCalc-Bench}~\citep{khandekar2024medcalc}, and
\textsc{CHAMP}~\citep{mao2024champ},
as well as three out-of-distribution (OOD) benchmarks:
\textsc{BigCodeBench}~\citep{zhuo2024bigcodebench},
\textsc{R3-Skill}~\citep{wang2026r3skill}, and
\textsc{SkillEval}~\citep{tan2026skt}.
The ID tasks cover theorem application, logical reasoning, medical
calculation, and mathematical reasoning.
We use an $8{:}1{:}1$ train/validation/test split for the ID data and select
the best checkpoint on validation.
We report ID results on the held-out test set and evaluate the same
checkpoint on three OOD benchmarks without further adaptation.

\noindent\textbf{Skill selection setting.}
In the main experiments, each catalog contains $K=16$ skills, including
all annotated skills for the task.
The policy is provided with the required number of skills but not
their ground-truth identities, except in the oracle baseline.
Historical skill annotations are available through the case memory
constructed during training. Both libraries remain frozen during evaluation.

\noindent\textbf{Baselines.}
We compare the following methods on two LLM backbones:
\textsc{Qwen3-4B-Instruct-2507}~\citep{yang2025qwen3} and
\textsc{Llama-3.1-8B-Instruct}~\citep{grattafiori2024llama3}.
We first include controlled baselines:
\textbf{Base Model} without RL training,
\textbf{Skill-Free RL} without skill conditioning,
\textbf{Oracle-Skill RL} with ground-truth skills provided to the executor,
and \textbf{Full-Skill RL} with all $16$ candidate skills exposed during
execution.
We further compare against
\textbf{GRPO}~\citep{shao2024deepseekmath}, which applies one trajectory
advantage to both selection and execution;
\textbf{Skill-R1}~\citep{vishe2026skillr1};
\textbf{SkillRL (adapted)}~\citep{xia2026skillrl}, with persistent
skill revision disabled under our interaction protocol; and
\textbf{SkillGate}~\citep{li2026skillgate}, reproduced under the same
candidate setting.
\textbf{SkillGate + Retry} is trained under an extended interaction
protocol that allows one retry after failure, providing a baseline
with an additional recovery opportunity comparable to SPIRE.
The ablation \textbf{SPIRE w/o M\&R} disables case memory and persistent
skill revision while retaining reflective recovery and stage-aware
credit assignment.

\noindent\textbf{Evaluation metrics.}
We use three evaluation metrics.
\textbf{Skill Hit} measures the fraction of instances whose initial skill
selection contains at least one ground-truth skill;
\textbf{Task Success} measures final task accuracy; and
\textbf{Joint Success} requires both a successful initial skill hit and a
correct final answer.

For ID evaluation, aggregate metrics are computed by pooling instances
across the four task families in the corresponding evaluation split.
For OOD evaluation, Skill Hit is macro-averaged over BigCodeBench,
R3-Skill, and SkillEval, while Task Success is macro-averaged over
BigCodeBench and SkillEval, since R3-Skill evaluates skill selection only.
Metrics are reported only where applicable.
All task outcomes are evaluated with deterministic verifiers rather
than LLM judges.

\subsection{Main Results}
\label{sec:main_results}

\begin{table*}[t]
\centering
\setlength{\abovecaptionskip}{2pt}
\setlength{\belowcaptionskip}{3pt}
\caption{
Main ID and OOD results (\%).
\textbf{Bold} and \underline{underlined} denote the best and second-best
non-oracle aggregate results for each backbone.
}
\label{tab:main_results}

\begin{threeparttable}
\fontsize{8}{10}\selectfont
\setlength{\tabcolsep}{1.6pt}
\renewcommand{\arraystretch}{1.09}
\newcommand{\resultgroup}[1]{{\small\textbf{#1}}}
\newcommand{\resultcol}[2]{\shortstack{\textbf{#1}\\\textbf{#2}}}
\newcommand{\datasetcol}[1]{\raisebox{1.02ex}{\textbf{#1}}}
\begin{tabular*}{\linewidth}{@{\extracolsep{\fill}}l@{\hskip 6pt}cccc@{\hskip 6pt}ccc@{\hskip 8pt}ccc@{\hskip 6pt}cc@{}}
\toprule
& \multicolumn{7}{@{}c@{\hskip 8pt}}{\resultgroup{In-Distribution (ID)}}
& \multicolumn{5}{@{}c@{}}{\resultgroup{Out-of-Distribution (OOD)}} \\
\cmidrule(r{8pt}){2-8}\cmidrule{9-13}
\resultgroup{Method}
& \multicolumn{4}{@{}c@{\hskip 6pt}}{\textbf{Per-Dataset Task Success}}
& \multicolumn{3}{@{}c@{\hskip 8pt}}{\textbf{Overall Performance}}
& \multicolumn{3}{@{}c@{\hskip 6pt}}{\textbf{Per-Dataset Results}}
& \multicolumn{2}{@{}c@{}}{\textbf{Overall Performance}} \\
\cmidrule(r{6pt}){2-5}\cmidrule(r{8pt}){6-8}
\cmidrule(r{6pt}){9-11}\cmidrule{12-13}
& \datasetcol{TQA} & \datasetcol{Logic} & \datasetcol{Med} & \datasetcol{CHAMP}
& \resultcol{Skill}{Hit} & \resultcol{Task}{Success} & \resultcol{Joint}{Success}
& \makebox[19pt]{\resultcol{BCB}{Task}} & \makebox[20pt]{\resultcol{R3}{Hit}} & \resultcol{SE}{Task}
& \makebox[32pt]{\resultcol{Skill}{Hit}} & \makebox[35pt]{\resultcol{Task}{Success}} \\
\midrule
\multicolumn{13}{c}{\resultgroup{Qwen3-4B-Instruct}}\\
\midrule

Base Model
& 78.4 & 75.0 & 75.5 & 73.9
& 69.6 & 76.0 & 55.1
& 51.7 & 65.9 & 4.0
& \underline{84.0} & 27.9
\\

\addlinespace[1pt]

Skill-Free RL
& 68.9 & 75.0 & 25.5 & 82.6
& -- & 54.8 & --
& 23.0 & 66.2 & 6.0
& -- & 14.5
\\

Oracle-Skill$^\dagger$
& 62.2 & 96.1 & 87.3 & 87.0
& 100.0 & 83.0 & 83.0
& 51.2 & 67.5 & 15.0
& 89.2 & 33.1
\\

Full-Skill RL
& 71.6 & 81.6 & 54.5 & 78.3
& -- & 68.2 & --
& 40.4 & 66.7 & 7.0
& -- & 23.7
\\

\midrule

GRPO
& 67.6 & 89.5 & 82.7 & 73.9
& 68.2 & 79.9 & 56.2
& 42.9 & 74.3 & 11.0
& 73.0 & 27.0
\\

Skill-R1
& 77.0 & 88.2 & 83.6 & 82.6
& 68.9 & 83.0 & 59.7
& 46.3 & 56.5 & 13.0
& 69.9 & 29.7
\\

SkillRL$^{*}$
& 86.5 & 92.1 & 90.9 & 73.9
& 74.9 & 88.7 & 67.8
& 53.3 & 67.4 & 6.0
& 75.7 & 29.6
\\

SkillGate
& 68.9 & 92.1 & 85.5 & 78.3
& 86.6 & 82.3 & 74.6
& 45.1 & 77.6 & 3.0
& 73.3 & 24.1
\\

SkillGate + Retry
& 81.1 & 98.7 & 84.5 & 69.6
& 70.7 & 86.2 & 61.5
& 51.8 & 72.1 & 12.0
& 83.1 & 31.9
\\

\midrule

SPIRE w/o M\&R
& 83.8 & 100.0 & 90.9 & 82.6
& \underline{86.9}
& \underline{90.8}
& \underline{79.5}
& 54.9 & 70.9 & 9.0
& \textbf{85.5}
& \underline{32.0}
\\

\textbf{SPIRE}
& 85.1 & 100.0 & 93.6 & 82.6
& \textbf{95.1}
& \textbf{92.2}
& \textbf{88.0}
& 55.8 & 76.8 & 15.0
& 83.4
& \textbf{35.4}
\\

\midrule
\multicolumn{13}{c}{\resultgroup{Llama-3.1-8B-Instruct}}\\
\midrule

Base Model
& 36.91 & 46.05 & 57.73 & 0.00
& 68.20 & 44.52 & 36.40
& 16.2 & 43.4 & 0.0
& 42.4 & 8.1
\\

\addlinespace[1pt]

Skill-Free RL
& 36.00 & 92.11 & 45.45 & 31.82
& -- & 54.42 & --
& 13.6 & 35.9 & 1.0
& -- & 7.3
\\

Full-Skill RL
& 24.83 & 89.47 & 18.64 & 40.00
& -- & 40.99 & --
& 3.1 & 22.7 & 2.0
& -- & 2.5
\\

\midrule

GRPO
& 48.00 & 86.84 & 73.64 & 27.27
& 75.97 & 66.78 & 52.65
& 25.4 & 75.9 & 1.0
& 77.8 & 13.2
\\

Skill-R1
& 43.62 & 82.89 & 70.91 & 37.78
& 66.96 & 64.31 & 47.70
& 12.3 & 37.6 & 3.0
& 36.8 & 7.6
\\

SkillRL$^{*}$
& 55.70 & 93.42 & 65.00 & 46.67
& 74.56 & 68.73 & 50.00
& 23.7 & 72.1 & 3.0
& 82.1 & 13.3
\\

SkillGate
& 54.36 & 84.87 & 70.91 & 46.67
& 87.63 & 68.37 & 62.37
& 24.1 & 78.6 & 1.0
& 78.1 & 12.6
\\

SkillGate + Retry
& 51.68 & 99.34 & 66.82 & 51.11
& 79.86 & \underline{70.32} & 54.06
& 18.4 & 68.9 & 1.0
& 75.3 & 9.7
\\

\midrule

SPIRE w/o M\&R
& 57.05 & 98.03 & 78.64 & 46.67
& \underline{87.81}
& \textbf{75.62}
& \textbf{67.67}
& 29.4 & 73.7 & 4.0
& \underline{82.2}
& \underline{16.7}
\\

\textbf{SPIRE}
& 55.03 & 94.74 & 68.64 & 42.22
& \textbf{93.11}
& 69.96
& \underline{66.43}
& 32.9 & 72.2 & 6.0
& \textbf{86.0}
& \textbf{19.4}
\\

\bottomrule

\end{tabular*}

\begin{tablenotes}[flushleft]
\fontsize{8}{9.6}\selectfont
\item[] \textbf{ID.} Overall scores pool instances from TheoremQA (TQA), LogicBench (Logic), MedCalc-Bench (Med), and CHAMP.
\item[] \textbf{OOD.} We report Task Success for BigCodeBench (BCB) and SkillEval (SE), and Skill Hit for R3-Skill (R3).
We macro-average Skill Hit across all three benchmarks and Task Success across BCB and SE.
\item[] Dashes indicate undefined metrics for methods without explicit skill selection.
\item[$*$] SkillRL is adapted to our interaction protocol with persistent skill revision disabled.
\item[$\dagger$] Oracle-Skill uses annotated ground-truth skills and is excluded from the non-oracle rankings.
\end{tablenotes}
\end{threeparttable}
\end{table*}
Table~\ref{tab:main_results} compares SPIRE, its ablation, and the baselines.
\textbf{In-distribution performance.}
With Qwen3-4B, SPIRE leads the non-oracle methods on all three aggregate
metrics, with $95.1\%$ Skill Hit, $92.2\%$ Task Success, and $88.0\%$ Joint
Success. Adding case memory and skill revision raises Joint Success from
$79.5\%$ to $88.0\%$.
With Llama-3.1-8B, the same additions raise Skill Hit from $87.81\%$ to
$93.11\%$, while Task Success falls from $75.62\%$ to $69.96\%$.
The extra guidance helps both models find relevant skills, but the gains
in task execution depend on the backbone.
\textbf{Out-of-distribution performance.}
SPIRE achieves the highest mean Task Success on BigCodeBench and SkillEval
with both Qwen3-4B ($35.4\%$) and Llama-3.1-8B ($19.4\%$).
Across the three OOD benchmarks, SPIRE leads in Skill Hit with Llama-3.1-8B.
With Qwen3-4B, its Skill Hit ($83.4\%$) falls below that of the ablation
($85.5\%$).

\subsection{Ablation Study}
\label{sec:ablation}

We examine how SPIRE learns from recovery and how the resulting library
updates affect subsequent tasks.
Panels~(a)--(c) of Table~\ref{tab:ablations} disable case memory and
skill revision to isolate credit assignment and reflective recovery.
Panel~(d) varies memory and revision while holding the policy objective fixed.

\noindent\textbf{Does SPIRE need distinct credit for each interaction stage?}
Panel~(a) studies credit assignment across selection, execution, and
reflection.
Individual channels exhibit clear specialization: selection credit primarily
improves Skill Hit, whereas execution credit favors Task Success.
Combining these signals yields more balanced performance.
Moreover, separating the initial and recovery executions into independent
advantages improves Task Success from $87.3\%$ to $90.8\%$ and Joint Success
from $74.2\%$ to $79.5\%$ compared with sharing a single execution advantage,
supporting finer-grained stage-aware credit assignment.

\noindent\textbf{What makes reflective recovery effective?}
Panels~(b)--(c) examine both the information used by reflection and the credit
assigned to recovery decisions.
Structured reflection achieves the strongest overall recovery, reaching
$90.8\%$ Task Success and $79.5\%$ Joint Success.
Removing either failure or reflection context degrades performance, while
Retry Only achieves only $61.5\%$ Joint Success, showing that an additional
attempt alone is insufficient.
Free-form reflection attains higher Skill Hit but substantially lower Task
Success than structured reflection ($84.1\%$ vs.\ $90.8\%$), highlighting the
importance of structured failure diagnosis.
Panel~(c) further shows that action-aligned recovery credit is beneficial:
rewarding \textsc{Keep} by recovery success and \textsc{Replace} by the
improvement in routing quality ($\Delta\Phi$) achieves the strongest joint
performance, whereas \textsc{Keep}-only and mixed \textsc{Replace} rewards
reduce Joint Success.

\noindent\textbf{Do memory and skill revision work better together?}
Panel~(d) compares all four combinations of case memory and persistent
skill revision under the same three-channel credit setting.
Case memory alone improves Skill Hit from $85.2\%$ to $91.0\%$
and Joint Success from $74.2\%$ to $81.0\%$.
While skill revision alone provides little overall benefit,
combining it with case memory further improves Skill Hit,
Task Success, and Joint Success by $4.1$, $1.4$, and $4.9$
percentage points, respectively.
Notably, the effect of skill revision on Joint Success changes
from $-0.3$ to $+4.9$ percentage points when case memory is enabled,
yielding a positive interaction contrast of $5.2$ percentage points.
These results suggest that revising skills and retrieving past cases
are complementary ways to reuse experience.
\begin{table}[t]
\centering
\setlength{\abovecaptionskip}{2pt}
\setlength{\belowcaptionskip}{3pt}
\caption{
Ablation studies of SPIRE on ID tasks (\%).
Panels~(a)--(c) disable case memory and skill revision.
In (a), repeated labels denote a shared advantage. The three-channel variant
assigns both executions the same advantage based on the final outcome.
The four-channel variant normalizes each attempt separately. It is the
reference configuration in (b)--(c) and underlies both SPIRE rows of
Table~\ref{tab:main_results}.
Panel~(d) holds the three-channel setting fixed while varying memory and revision.
}
\label{tab:ablations}

\small
\setlength{\tabcolsep}{1.65pt}
\renewcommand{\arraystretch}{1.015}
\newcommand{\datasetcol}[1]{\raisebox{.90ex}{\textbf{#1}}}
\begin{tabular*}{\linewidth}{
@{\extracolsep{\fill}}
l
@{\hspace{2.0pt}}
c
@{\hspace{1.2pt}}
c
@{\hspace{1.2pt}}
c
@{\hspace{1.2pt}}
c
@{\hspace{8.0pt}}
cccc
@{\hspace{9.0pt}}
ccc
@{}
}
\toprule
\multicolumn{5}{@{}l}{\textbf{Configuration}}
& \multicolumn{4}{@{}c@{\hspace{9pt}}}{\textbf{Per-Dataset Task Success}}
& \multicolumn{3}{@{}c@{}}{\textbf{Overall Performance}} \\
\cmidrule(r{8pt}){6-9}\cmidrule{10-12}
\multicolumn{5}{@{}l}{}
& \datasetcol{TQA} & \datasetcol{Logic} & \datasetcol{Med} & \datasetcol{CHAMP}
& \shortstack{\textbf{Skill}\\\textbf{Hit}}
& \shortstack{\textbf{Task}\\\textbf{Success}}
& \shortstack{\textbf{Joint}\\\textbf{Success}} \\
\midrule

\multicolumn{12}{c}{\textit{(a) Credit assignment}}\\
\textbf{Variant}
& \textbf{Sel.}
& \textbf{Exec$_1$}
& \textbf{Ref.}
& \textbf{Exec$_2$}
& \multicolumn{7}{c}{}
\\

Select only
& $A_1$
&
&
&
& 60.8 & 90.8 & 84.5 & 52.2
& 81.3 & 77.4 & 65.7
\\

Task only
&
& $A_1$
&
& $A_1$
& 70.3 & 90.8 & 89.1 & 78.3
& 64.3 & 83.7 & 56.5
\\

Reflect only
&
&
& $A_1$
&
& 64.9 & 86.8 & 86.4 & 52.2
& 66.4 & 78.1 & 53.0
\\

Select + Task
& $A_1$
& $A_2$
&
& $A_2$
& 67.6 & 92.1 & 89.1 & 65.2
& \textbf{90.8} & 82.3 & 76.3
\\

Select + Reflect
& $A_1$
&
& $A_2$
&
& 63.5 & 93.4 & 89.1 & 56.5
& 88.3 & 80.9 & 72.8
\\

All (3-ch.)
& $A_1$
& $A_2$
& $A_3$
& $A_2$
& 83.8 & 96.1 & 84.5 & 82.6
& 85.2 & 87.3 & 74.2
\\

\textbf{All (4-ch.)}
& $A_1$
& $A_2$
& $A_3$
& $A_4$
& 83.8 & 100.0 & 90.9 & 82.6
& 86.9 & \textbf{90.8} & \textbf{79.5}
\\

\midrule
\multicolumn{12}{c}{\textit{(b) Reflection formulation}}
\\

\multicolumn{5}{@{}l}{No failure / reflection ctx.}
& 71.6 & 94.7 & 89.1 & 60.9
& 87.3 & 83.7 & 73.5
\\

\multicolumn{5}{@{}l}{No failure ctx.}
& 77.0 & 96.1 & 83.6 & 87.0
& 89.4 & 85.5 & 77.7
\\

\multicolumn{5}{@{}l}{No reflection ctx.}
& 86.5 & 89.5 & 86.4 & 82.6
& 86.9 & 86.9 & 77.0
\\

\multicolumn{5}{@{}l}{Free-form reflection}
& 67.6 & 93.4 & 90.0 & 78.3
& \textbf{91.5} & 84.1 & 77.4
\\

\multicolumn{5}{@{}l}{Retry only}
& 81.1 & 98.7 & 84.5 & 69.6
& 70.7 & 86.2 & 61.5
\\

\multicolumn{5}{@{}l}{\textbf{Structured reflection}}
& 83.8 & 100.0 & 90.9 & 82.6
& 86.9 & \textbf{90.8} & \textbf{79.5}
\\

\midrule
\multicolumn{12}{c}{\textit{(c) Recovery reward}}
\\

\multicolumn{5}{@{}l}{\textsc{Keep} only}
& 87.8 & 96.1 & 89.1 & 87.0
& 84.1 & 90.5 & 77.4
\\

\multicolumn{5}{@{}l}{\textbf{SPIRE recovery reward}}
& 83.8 & 100.0 & 90.9 & 82.6
& \textbf{86.9} & \textbf{90.8} & \textbf{79.5}
\\

\multicolumn{5}{@{}l}{Mixed \textsc{Replace}}
& 87.3 & 96.1 & 88.2 & 87.0
& 84.1 & 90.3 & 77.0
\\

\midrule
\multicolumn{12}{c}{\textit{(d) Case memory and skill revision}}
\\

\textbf{Variant}
& \multicolumn{2}{c}{\textbf{Case Memory}}
& \multicolumn{2}{c}{\textbf{Skill Revision}}
& \multicolumn{7}{c}{}
\\

w/o Mem., w/o Rev.
& \multicolumn{2}{c}{}
& \multicolumn{2}{c}{}
& 83.8 & 96.1 & 84.5 & 82.6
& 85.2 & 87.3 & 74.2
\\

w/o Mem., w Rev.
& \multicolumn{2}{c}{}
& \multicolumn{2}{c}{$\checkmark$}
& 79.7 & 100.0 & 86.4 & 60.9
& 84.1 & 86.2 & 73.9
\\

w Mem., w/o Rev.
& \multicolumn{2}{c}{$\checkmark$}
& \multicolumn{2}{c}{}
& 83.8 & 97.4 & 84.5 & 82.6
& 91.0 & 87.6 & 81.0
\\

\textbf{w Mem., w Rev.}
& \multicolumn{2}{c}{$\checkmark$}
& \multicolumn{2}{c}{$\checkmark$}
& 86.5 & 100.0 & 84.5 & 82.6
& \textbf{95.1} & \textbf{89.0} & \textbf{85.9}
\\

\bottomrule
\end{tabular*}
\vspace{-6pt}
\end{table}

\subsection{Further Analyses}
\label{sec:further_analysis}

We examine whether other models can use the resulting libraries, how the
policy and libraries change during training, and whether the policy can
recover beyond the single retry seen in training.

\noindent\textbf{Cross-Model Transfer.}\enspace
The policy and both libraries change during training. To isolate the
guidance retained in the libraries, we test whether a model can benefit
from them without updating its parameters. We freeze the case and revised
skill libraries built with Qwen3-4B and attach them to seven frozen models from the Qwen2.5~\citep{yang2024qwen25},
Qwen3, and Llama 3 families.
For each model, we compare performance with and without the libraries on
the same 283 held-out tasks. We report these paired evaluations separately
from the main experiments in Table~\ref{tab:main_results}.
As shown in Table~\ref{tab:library_transfer}, the libraries improve Skill Hit
for all seven models and Joint Success for six.
Skill Hit rises by $39.58$ percentage points on Qwen3-0.6B and $20.14$
points on Llama-3.1-8B. The corresponding Task Success gains are $5.30$
and $7.07$ points. These results suggest that the libraries are particularly
useful for recognizing relevant skills on new tasks.

\begin{table*}[t]
\centering

\setlength{\abovecaptionskip}{2pt}
\setlength{\belowcaptionskip}{3pt}

\caption{
Cross-model transfer of frozen SPIRE libraries (\%).
\textbf{Base} denotes the frozen model. \mbox{\textbf{+ SPIRE Libs.}}
adds the frozen case and revised skill libraries without additional training.
$\Delta$ denotes absolute improvement in percentage points.
}
\label{tab:library_transfer}

\small
\setlength{\tabcolsep}{2.6pt}
\renewcommand{\arraystretch}{0.96}

\begin{tabular}{@{}lccccccccc@{}}
\toprule
&
\multicolumn{3}{c}{\textbf{Base}}
&
\multicolumn{3}{c}{\textbf{+ SPIRE Libs.}}
&
\multicolumn{3}{c}{\textbf{$\Delta$ (pp)}}
\\
\cmidrule(lr){2-4}
\cmidrule(lr){5-7}
\cmidrule(lr){8-10}

\textbf{Model}
& \shortstack{\textbf{Skill}\\\textbf{Hit}}
& \shortstack{\textbf{Task}\\\textbf{Success}}
& \shortstack{\textbf{Joint}\\\textbf{Success}}
& \shortstack{\textbf{Skill}\\\textbf{Hit}}
& \shortstack{\textbf{Task}\\\textbf{Success}}
& \shortstack{\textbf{Joint}\\\textbf{Success}}
& \shortstack{\textbf{Skill}\\\textbf{Hit}}
& \shortstack{\textbf{Task}\\\textbf{Success}}
& \shortstack{\textbf{Joint}\\\textbf{Success}}
\\
\midrule

Qwen2.5-0.5B-Instruct
& 0.35 & 0.00 & 0.00
& 0.71 & 1.06 & 0.00
& +0.35 & +1.06 & +0.00
\\
Qwen2.5-1.5B-Instruct
& 22.26 & 10.95 & 5.30
& 61.48 & 17.31 & 14.13
& +39.22 & +6.36 & +8.83
\\
Qwen2.5-3B-Instruct
& 14.49 & 1.06 & 1.06
& 26.15 & 2.83 & 2.12
& +11.66 & +1.77 & +1.06
\\
Qwen3-0.6B
& 31.45 & 33.22 & 14.13
& 71.02 & 38.52 & 31.80
& +39.58 & +5.30 & +17.67
\\
Qwen3-1.7B
& 59.72 & 58.66 & 45.23
& 83.75 & 64.66 & 57.24
& +24.03 & +6.01 & +12.01
\\
Llama-3.1-8B-Instruct
& 59.72 & 34.28 & 25.09
& 79.86 & 41.34 & 39.22
& +20.14 & +7.07 & +14.13
\\
Qwen3-4B-Instruct-2507
& 69.96 & 75.62 & 55.12
& 90.46 & 76.78 & 68.24
& +20.50 & +1.16 & +13.12
\\

\bottomrule
\end{tabular}
\vspace{-5pt}
\end{table*}

\begin{figure*}[t]
    \centering
    \includegraphics[width=\linewidth]{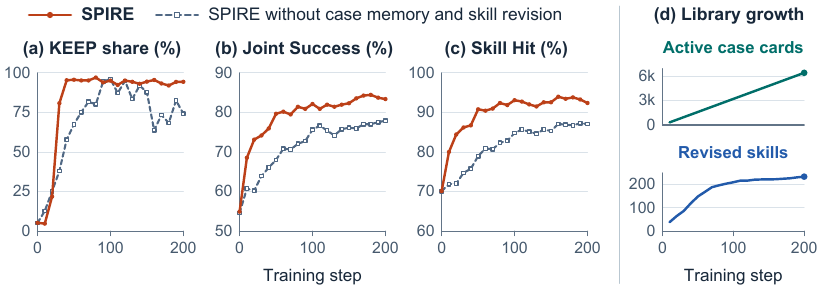}
    \caption{Training dynamics of SPIRE. \textbf{(a)} From step 40 onward, KEEP accounts for over 90\% of recovery decisions. \textbf{(b--c)} At step 200, SPIRE leads the ablation in both Joint Success and Skill Hit. \textbf{(d)} The case library grows steadily as the cumulative number of revised skills levels off.}
    \label{fig:training_dynamics}
\end{figure*}

\noindent\textbf{Training Dynamics.}\enspace
Figure~\ref{fig:training_dynamics} tracks how SPIRE learns to recover
as the libraries evolve. From step 40 onward, the policy chooses
\textsc{keep} in over $90\%$ of recovery decisions. At step 200, the
initial selection already included at least one annotated skill in
$91.1\%$ of failed attempts. Many remaining failures thus occur even
when the agent has access to a relevant skill.
At the same checkpoint, SPIRE outperforms the ablation without memory
and revision on both Skill Hit and Joint Success. The case library
continues to grow as the number of distinct skills revised levels off.

\noindent\textbf{Recursive Test-Time Recovery.}\enspace
We freeze a checkpoint trained with one recovery round ($R=1$) and evaluate
$R\in\{0,1,2,3\}$ on 566 held-out tasks without additional training.
As shown in Table~\ref{tab:recursive_recovery}, Task Success rises
monotonically from $83.92\%$ at $R=0$ to $89.58\%$ at $R=1$ and $90.64\%$ at
$R=3$.
Among 91 initial failures, SPIRE cumulatively recovers 32, 33, and 38 cases for
$R=1,2,3$, increasing the recovery rate from $35.16\%$ to $41.76\%$.
Initial Skill Hit remains fixed at $93.99\%$, confirming that the additional
gains arise after initial selection and that the learned recovery behavior can
be recursively reused beyond its training-time interaction depth.

\begingroup
\setlength{\intextsep}{6pt}
\begin{table}[!htb]
\centering
\let\normalsize\small
\setlength{\abovecaptionskip}{0pt}
\setlength{\belowcaptionskip}{2pt}
\caption{
Recursive test-time recovery of SPIRE (\%).
The policy is trained with one recovery round ($R{=}1$) and evaluated with
up to $R\in\{0,1,2,3\}$ rounds without additional training.
The maximum number of model calls is $2+2R$.
\textbf{Recovery Rate} denotes the fraction of the 91 initial failures that
are eventually recovered.
}
\label{tab:recursive_recovery}

\small
\setlength{\tabcolsep}{3.0pt}
\renewcommand{\arraystretch}{1.05}

\begin{tabular}{@{}cccccc@{}}
\toprule

\textbf{Recovery Rounds $R$}
&
\textbf{Max. Model Calls}
&
\textbf{Task Success}
&
\textbf{$\Delta$ (pp)}
&
\textbf{Recovery Rate}
&
\textbf{Solved at Exec. 1/2/3/4}
\\

\midrule

0 & 2 & 83.92 & ---  & 0.00  & 475\,/\,0\,/\,0\,/\,0 \\
1 & 4 & 89.58 & +5.7 & 35.16 & 475\,/\,32\,/\,0\,/\,0 \\
2 & 6 & 89.75 & +5.8 & 36.26 & 475\,/\,32\,/\,1\,/\,0 \\
3 & 8 & 90.64 & +6.7 & 41.76 & 475\,/\,32\,/\,1\,/\,5 \\

\bottomrule
\end{tabular}
\end{table}
\endgroup

\subsection{Learning without Ground-Truth Skill Annotations}
\label{sec:spire_judge}

Our main experiments use ground-truth skill annotations to build candidate
catalogs and supervise selection. Since these annotations can be costly to
obtain, we ask whether SPIRE can improve skill selection and task execution
without them during training.

\noindent\textbf{Experimental Setup.}\enspace
For each task, we keep the top 16 of $26{,}262$ skills ranked by BM25,
even if none is a ground-truth skill. A frozen
\textsc{Qwen2.5-14B-Instruct}~\citep{yang2024qwen25} serves as an offline
judge using only the task description and candidate metadata.
To reduce order effects, we query the judge on three independently
shuffled versions of each catalog and retain the predicted skill set
with the highest mean set-level $F_1$ against the other two.

\textbf{SPIRE-Judge} uses this predicted set in place of $\mathcal{G}_x$
for the \emph{Select} and \textsc{Replace} rewards in Equation~\eqref{eq:rewards}.
The same pseudo-labels guide case-memory construction and persistent skill revision.
The original deterministic verifiers still determine task correctness.

We retrain GRPO and SPIRE-Judge with \textsc{Qwen3-4B-Instruct-2507} for
120 steps with eight rollouts per task. Both methods use identical splits
and catalogs. Both policies receive the judge's predicted skill count
for each task. GRPO receives only the final task reward.
We select checkpoints independently by validation Task Success and test
both methods on the same 283 held-out ID instances. We use ground-truth
skill annotations only for offline evaluation.

\begin{table}[!htb]
\centering
\setlength{\abovecaptionskip}{2pt}
\setlength{\belowcaptionskip}{4pt}
\caption{ID results (\%) without ground-truth skill annotations during training.
Both methods use the same BM25 catalogs. We evaluate Skill Hit and Joint
Success against the original annotations. SPIRE-Judge ($R=0$) reports
the first attempts from the same trajectories as SPIRE-Judge ($R=1$).
$\Delta$ compares SPIRE-Judge ($R=1$) with GRPO in percentage points
before rounding.}
\label{tab:spire_judge}
\small
\setlength{\tabcolsep}{3pt}
\renewcommand{\arraystretch}{1.16}
\begin{tabular*}{\linewidth}{@{\extracolsep{\fill}}l@{\hskip 9pt}cccc@{\hskip 11pt}ccc@{}}
\toprule
\textbf{Method}
& \multicolumn{4}{@{}c@{\hskip 11pt}}{\textbf{Per-Dataset Task Success}}
& \multicolumn{3}{@{}c@{}}{\textbf{Overall Performance}} \\
\cmidrule(r{10pt}){2-5}\cmidrule{6-8}
& \textbf{TQA} & \textbf{Logic} & \textbf{Med} & \textbf{CHAMP}
& \textbf{Skill Hit} & \textbf{Task Success} & \textbf{Joint Success} \\
\midrule
GRPO
& \textbf{82.43} & 76.32 & 79.09 & 73.91
& 57.60 & 78.80 & 47.70 \\
SPIRE-Judge ($R=0$)
& 78.38 & 86.84 & 80.91 & \textbf{78.26}
& \textbf{65.02} & 81.63 & 53.36 \\
SPIRE-Judge ($R=1$)
& \textbf{82.43} & \textbf{90.79} & \textbf{84.55} & \textbf{78.26}
& \textbf{65.02} & \textbf{85.16} & \textbf{56.18} \\
\midrule
$\Delta$ over GRPO (pp)
& +0.00 & +14.47 & +5.45 & +4.35
& \textbf{+7.42} & \textbf{+6.36} & \textbf{+8.48} \\
\bottomrule
\end{tabular*}
\end{table}

\noindent\textbf{Main Results.}\enspace
With one recovery round, SPIRE-Judge improves Skill Hit, Task Success,
and Joint Success over GRPO by $7.42$, $6.36$, and $8.48$ percentage
points, respectively (Table~\ref{tab:spire_judge}). Of the 36 tasks with
differing outcomes, SPIRE-Judge solves 27 and GRPO solves nine.
The Task Success gain is significant ($p=0.0039$, two-sided exact McNemar test).

\noindent\textbf{Skill Selection.}\enspace
BM25 retrieves at least one ground-truth skill for 204 of 283 test
instances, capping Skill Hit at $72.08\%$ for both methods. SPIRE-Judge
selects one on 184 of these 204 instances ($90.20\%$).
Across the test set, Skill Hit rises from $57.60\%$
for GRPO to $65.02\%$ for SPIRE-Judge before any recovery
($p<0.001$, two-sided exact McNemar test).

\noindent\textbf{Reflective Recovery.}\enspace
Only SPIRE-Judge can retry, so we also compare first attempts.
SPIRE-Judge solves 231 of 283 tasks ($81.63\%$) versus 223 for GRPO
($78.80\%$). The $2.83$-point gap is not significant ($p=0.229$).
The retry resolves 10 of 52 initial failures ($19.23\%$), raising Task
Success by $3.53$ percentage points to $85.16\%$. These results suggest
that SPIRE-Judge can learn to select relevant skills from LLM-generated
pseudo-labels and still recover from failed executions.

\clearpage
\subsection{Case Study}
\label{sec:case_study}

Table~\ref{tab:case_study} illustrates how SPIRE recovers from selection
and execution errors on MedCalc-Bench.
Appendix~\ref{app:case_study} traces how the recovery in
Figure~\ref{fig:spire} informs skill revision, case retrieval, and the
policy update.

\begin{table}[!htbp]
\centering
\caption{Two representative reflective recovery trajectories.}
\label{tab:case_study}
\small
\setlength{\tabcolsep}{5pt}
\renewcommand{\arraystretch}{1.05}
\begin{tabular}{@{}lllll@{}}
\toprule
\textbf{Case} & \textbf{Failure} & \textbf{Skill: Before $\rightarrow$ After}
& \textbf{Action} & \textbf{Answer} \\
\midrule
A & Selection
& APACHE II $\rightarrow$ QTc Rautaharju
& \textsc{Replace}
& $202 \rightarrow 306$ \\
B & Execution
& SOFA $\rightarrow$ SOFA
& \textsc{Keep}
& $8 \rightarrow 9$ \\
\bottomrule
\end{tabular}
\end{table}

In Case A, SPIRE attributes the failure to \emph{selection}: the agent initially
uses an unrelated APACHE II skill and an incorrect QT-correction formula.
Reflection replaces it with the QTc Rautaharju skill, changing both the
reasoning and answer from $202$ to the correct $306$; the recovered failure
also contributes a persistent selection hint to the skill description.

In Case B, the correct SOFA skill is already selected, but execution assigns
$256.25$ to the wrong scoring interval.
SPIRE instead attributes the error to \emph{execution}, keeps the skill, and
corrects the score from $8$ to $9$.
Both retries succeed. In Case A, SPIRE rewards the switch for improving
skill selection. In Case B, it rewards retaining the skill because the
revised execution succeeds.

\section{Conclusion}

We introduced SPIRE to study how the experience of recovering from a
failed attempt can improve both a skill library and the policy that
uses it. A switch to a previously overlooked skill can guide a revision
to its description. Repeated errors in applying a skill can guide
revisions to its instructions. The same rollouts provide cases for
later tasks and allow the policy to learn separately from the initial
attempt and the retry.
On Qwen3-4B, separating credit for the two executions raises Joint
Success from $74.2\%$ to $79.5\%$ with both library updates disabled.
With separate execution advantages, adding case memory and skill revision
raises Joint Success from $79.5\%$ to $88.0\%$.
In the three-channel ablation, skill revision improves Joint Success
only when case memory is enabled. The frozen libraries improve initial skill
selection across all seven models in our transfer study, although
better selection does not always lead to a correct answer.

\noindent\textbf{Limitations and Future Work.}
Section~\ref{sec:spire_judge} shows that LLM-generated pseudo-labels can
support skill selection and recovery without ground-truth skill annotations.
This setting still relies on an external judge to identify relevant skills.
Learning from task outcomes alone remains an open question.
Recovery also requires reliable correctness feedback at inference time.
On a yes/no question, a verifier that rejects ``yes''
reveals that ``no'' is correct. Recovery gains on such tasks may therefore
reflect the information in the feedback as well as the quality of the
reflection.

\section*{AI Usage Statement}

We used generative AI tools during the research process for brainstorming,
discussing methodological and experimental choices, searching for relevant
literature, and improving the clarity of the manuscript. Any references found
with AI assistance were checked against the original sources before use.

AI tools were not used to determine experimental results or replace the
evaluation procedures described in the paper. All research decisions, analyses,
experiments, and final writing were reviewed and finalized by the authors.

\clearpage
\appendix
\raggedbottom
\section{Additional Implementation Details}
\label{app:implementation}

We describe the data and training configuration for SPIRE, how it
builds the case library and revises skills, and how the verifiers
evaluate each attempt.

\subsection{Task and Data Statistics}

The global skill corpus contains $26{,}262$ reusable skills.
For each task $x$, the retriever constructs a fixed candidate catalog
$\mathcal{C}_x$ containing $K=16$ skills.
During selection, the policy sees skill identifiers, names, and
descriptions alongside retrieved routing cases. It sees a skill's body
only after selecting it.

The training set contains $2{,}264$ tasks: 598 from TheoremQA, 608 from
LogicBench, 880 from MedCalc-Bench, and 178 from CHAMP.
We additionally use 283 validation and 283 test instances.
The test split contains 74 TheoremQA, 76 LogicBench, 110 MedCalc-Bench, and
23 CHAMP instances.
Most tasks require a single skill: among the training instances,
$2{,}171$ have $|\mathcal{G}_x|=1$, while 93 require multiple skills.
In the main experiments, all methods receive the required skill count
$|\mathcal{G}_x|$. In Section~\ref{sec:spire_judge}, both methods use the
count predicted by the judge.

\subsection{Training Configuration}

Table~\ref{tab:app_training_config} summarizes the training configuration used
for the main Qwen3-4B experiments.

\begin{table}[ht]
\centering
\caption{Training configuration used for SPIRE.}
\label{tab:app_training_config}
\small
\setlength{\tabcolsep}{6pt}
\renewcommand{\arraystretch}{1.05}
\begin{tabular}{@{}ll@{}}
\toprule
\textbf{Configuration} & \textbf{Value} \\
\midrule
Backbone & Qwen3-4B-Instruct-2507 \\
Learning rate & $1\times10^{-6}$ \\
Rollouts per task & $G=8$ \\
Tasks per step & 32 ($256$ trajectories) \\
PPO mini-batch size & 128 \\
Micro-batch per GPU & 1 \\
Maximum prompt / response length & 8,192 / 10,240 \\
Maximum rollout model length & 20,480 \\
Rollout temperature & 1.0 \\
KL coefficient & 0.01 \\
Gradient checkpointing & Enabled \\
Tensor parallelism & 1 \\
Validation frequency & Every 10 steps \\
Checkpoint frequency & Every 50 steps \\
Random seed & 42 \\
Hardware & 1 node $\times$ 4 GPUs \\
Runtime & Ray + FSDP + vLLM \\
Maximum interaction steps & 4 \\
\bottomrule
\end{tabular}
\end{table}

The main SPIRE results with Qwen3-4B reported in the paper correspond to the
checkpoint selected at training step 210.

\subsection{Case Library}
\label{app:cases}

SPIRE creates one card for each group of $G=8$ rollouts sampled together
for a task. The task ID and training dump jointly identify the card.
Sampling the same task in a later dump produces a new card.
A case records the number of successful and failed trajectories, initial
gold-skill hits, recovery outcomes, frequently selected non-gold skills,
representative successful strategies when available, and representative
failure diagnoses.

New case cards are first written to a pending buffer and are published to the
active Case Library every 10 training dumps.
The active library remains frozen between publications.
Retrieval excludes all cards from the current task, including earlier dumps.
Validation is read-only and never modifies either cases or skills.

Case retrieval is lexical and does not invoke an additional LLM.
For a query task $q$ and a stored case $q'$, the retrieval score is
\[
s(q,q')
=
0.78\,\mathrm{sim}(q,q')
+
0.12\,\mathbf{1}[\text{same data source}]
+
0.10\,\mathrm{clip}(r_{\mathrm{gold}},0,1),
\]
where $r_{\mathrm{gold}}$ denotes the gold-selected success rate of the stored
case.
Cases with similarity below $0.08$ are discarded.
We consider the top four cases for positive routing examples and retrieve
up to two cases for execution.

Both successful and failed cases can guide skill selection.
For execution, the selected skill must be among the case's annotated
skills. The case must also contain a successful rollout whose initial
selection included an annotated skill.
All explicit \texttt{<answer>...</answer>} spans are removed before historical
experience is inserted into a new prompt.

\subsection{Skill Revision from Selection and Execution Errors}
\label{app:revisions}

Table~\ref{tab:app_revision_patterns} lists the four patterns SPIRE uses to revise skills.

\begin{table}[ht]
\centering
\caption{Failure patterns used for persistent skill revision.}
\label{tab:app_revision_patterns}
\small
\setlength{\tabcolsep}{4pt}
\renewcommand{\arraystretch}{1.06}
\begin{tabular}{@{}lll@{}}
\toprule
\textbf{Pattern} & \textbf{Trigger} & \textbf{Revised field} \\
\midrule
P1: Selection bottleneck
& Gold skill succeeds when selected, but is often missed
& Description \\
P2: Content insufficient
& Gold skill is selected but never succeeds
& Content \\
P3: Replace recovery
& \textsc{Replace} changes a non-gold selection to gold and succeeds
& Description \\
P4: Execution deep error
& \textsc{Keep} is followed by another failed execution
& Content \\
\bottomrule
\end{tabular}
\end{table}

Revision proposals follow the priority
P4 $>$ P3 $>$ P2 $>$ P1, and at most one proposal is generated for each
skill in a revision cycle.
Revisions are implemented as overlays:
\[
s_{\mathrm{eff}}=s\oplus\Delta s,
\]
so the original skill description and content are preserved.
Description revisions append a concise routing hint, whereas content revisions
append recurring pitfalls and recommended execution strategies.

\subsection{Deterministic Verification}

All task outcomes are evaluated using deterministic dataset-specific
verifiers rather than LLM judges.
The verifier first extracts the content inside
\texttt{<answer>...</answer>}; if the span is absent, the full response is
passed to the dataset evaluator as a fallback.
TheoremQA uses type-specific integer, floating-point, Boolean, or list
evaluation; LogicBench normalizes yes/no answers; MedCalc-Bench uses its numeric
tolerance rules; and CHAMP uses its numeric or closed-form evaluator.
Verifier exceptions are treated as incorrect predictions.
\section{Prompt Templates}
\label{app:prompts}

This section provides the prompt templates used by SPIRE.
Placeholders enclosed in braces are instantiated at runtime.
The 16 catalog entries show skill metadata. SPIRE can also retrieve
routing cases before selection and execution cases after selection.

\subsection{Selection and Execution}

\begin{spireprompt}{Skill Selection}
You are a skill-augmented problem-solving agent. You may solve the problem
with the help of {n} external skill(s) from the catalog below.

## Candidate Skill Catalog (16 skills, contents hidden)
- [skill_xxxxx] Name: Description
- ... (16 entries)

## Problem
{question}

## Your task
Select exactly {n} skill(s) that provide the capabilities needed to solve
the problem. Judge only from the catalog entries.

Think briefly, then output one line per selected skill:
<select>skill_xxxxx</select>

If {n} > 1, output all selected skills and then close with:
<stop_select/>
\end{spireprompt}

\begin{spireprompt}{Initial Execution}
## Loaded Skill(s)
### Skill 1: [skill_xxxxx] Name
{skill body, truncated to 8000 chars}
...

## Problem
{question}

## Your task (step 2 of 2)
Use the loaded skill(s), or your own knowledge if they prove unhelpful.
Reason step by step, then:
<answer>...</answer>
{answer-format hint}
\end{spireprompt}

\subsection{Reflection and Recovery}

The template below summarizes both forms of \emph{Reflect}. The final
line depends on the number of skills. For one skill, the policy uses
\texttt{KEEP} or \texttt{REPLACE skill\_xxxxx} inside the
\texttt{<reconfig>} tags. For multiple skills, it uses \texttt{SET}
to list the complete selection. SPIRE scores an unchanged set as
\textsc{keep} and a changed set as \textsc{replace}.

\begin{spireprompt}{Skill Reflection}
## Problem
{question}

## Loaded skill(s) (round 1)
{selected skills}

## Your previous solution (incorrect)
{previous solution}

Your answer "{previous answer}" is incorrect.
You have ONE recovery opportunity.

## Candidate Skill Catalog (unchanged)
- [skill_xxxxx] Name: Description
- ... (16 entries)

## Your task: Diagnose and Recover
1. DIAGNOSE the specific error. Identify the exact step or calculation that
   went wrong and determine whether the failure comes from skill selection,
   skill execution, or both.
2. STRATEGY: state one or two concrete changes for the next attempt.
3. RECONFIGURE the skill set according to your diagnosis.

If the current skill(s) are appropriate, keep them unchanged.
Otherwise, replace the inappropriate skill(s) with better candidates.
The final configuration must contain exactly {n} distinct catalog skills.

Output in exactly this format:
<reflect>
Attribution: selection|execution|mixed
Diagnosis: [quote the specific error]
Strategy: [what to do differently]
</reflect>
<reconfig>KEEP</reconfig>

or, when changing the skill configuration:
<reconfig>SET skill_xxxxx[, skill_yyyyy, ...]</reconfig>
\end{spireprompt}

\begin{spireprompt}{Recovery Execution}
## Loaded Skill(s)
### Skill 1: [skill_xxxxx] Name
{skill body}
...

## Problem
{question}

## Previous Attempt (Incorrect)
Your answer was: "{previous answer, <=200 chars}"
Your reasoning (truncated):
{previous solution, <=1500 chars}

## Your Diagnosis (from reflection)
{diagnosis, <=500 chars}

## Your Recovery Strategy
{strategy, <=500 chars}

## Recovery Task
Based on your diagnosis and strategy above, solve the problem correctly this
time. Avoid the specific error you identified. Reason step by step, then:
<answer>...</answer>
{answer-format hint}
\end{spireprompt}

\subsection{Case-Memory Injection}

Case memory is inserted directly into the corresponding interaction prompt.
Routing memory is exposed before selection, whereas execution memory is
retrieved only after a skill has been selected.

\begin{spireprompt}{Routing Memory}
## Retrieved Case Memory (evidence, not ground truth)
Similar past cases suggest the following skill distinctions.
Do not copy answers from them.

- Similar {data_source}: required [{gold skill ids}] {skill name};
  task: {question, <=220 chars}

- Similar {data_source}: required [{gold skill ids}] {skill name};
  task: {question, <=220 chars}

- Similar but different case: required [{other skill ids}] {skill names};
  task: {question, <=180 chars}
\end{spireprompt}

Before selection, the policy sees at most two positive cases and one
contrasting case.

\begin{spireprompt}{Execution Memory}
## Successful Usage Cases for [{skill_gid}]
These are sanitized patterns from related tasks.
Do not copy their final answers.

### Related task: {question, <=220 chars}
Pattern: {successful strategy or excerpt, <=650 chars}
Previous pitfall: {failure diagnosis, <=320 chars}
\end{spireprompt}

At most two execution cases are retrieved.
All explicit \texttt{<answer>...</answer>} spans are removed from
prompt-facing memory.

\subsection{Skill-Revision Templates}

Routing and execution failures modify different fields of a skill.
The original skill is preserved, and all revisions are maintained as overlays.

\begin{spireprompt}{Description Revision}
[Selection hint: verified correct for {data_source} problems like:
"{question, <=120 chars}"]
\end{spireprompt}

\begin{spireprompt}{Content Revision}
### Usage Insights (learned from training experience)

**Common pitfalls to avoid:**
- {pitfall from failure diagnoses, up to 4}

**Recommended approaches:**
- {approach from recovery strategies, up to 4}
\end{spireprompt}

At most eight recent insight records are retained for each skill, and a
description hint is appended at most once per skill.

\noindent\textbf{Answer-format constraints.}
Execution prompts additionally specify the dataset-specific output format:
TheoremQA uses integer, decimal, Boolean, or list answers as appropriate;
LogicBench requires \texttt{yes}/\texttt{no};
MedCalc-Bench requires a numeric value; and CHAMP accepts a number or
closed-form expression.
All final predictions are enclosed by
\texttt{<answer>...</answer>}.

\section{Case Study: How SPIRE Learns from Recovery}
\label{app:case_study}

We follow the TheoremQA rollout in Figure~\ref{fig:spire} to show what
SPIRE changes in the skill library, records in memory, and learns from
the two execution attempts.

\subsection{Case Overview}

\begin{spirecase}{Task and Skill Configuration}

\begin{tabular}{@{}p{0.20\linewidth}p{0.73\linewidth}@{}}
\textbf{Task} &
Find the sum of all positive integers less than $196$ and relatively prime
to $98$. \\[3pt]

\textbf{Gold skill} &
\texttt{skill\_00230}: \emph{Euler's Totient Theorem and Phi Function}. \\[3pt]

\textbf{Initial skill} &
\texttt{skill\_00387}: \emph{Divisibility from a Product Divisor}. \\[3pt]

\textbf{Catalog} &
16 candidate skills; gold-set cardinality $|\mathcal{G}_x|=1$. \\
\end{tabular}

\end{spirecase}

At training dump 49, none of the eight rollouts initially selects the gold
skill: seven choose \texttt{skill\_00387} and one chooses
\texttt{skill\_00386}.
The group therefore provides a clear routing-miss example for examining
failure recovery and subsequent library updates.

\subsection{Rollout-Group Outcomes}

\begin{spirecase}{Eight Rollouts from the Same Task}

\centering
\begin{tabular}{@{}lc@{\qquad}lc@{}}
\toprule
Rollouts & 8 & Initial gold hits & 0 \\
Initial \texttt{00387} & 7 & Final successes & 8 \\
Initial \texttt{00386} & 1 & Recovery successes & 1 \\
\bottomrule
\end{tabular}

\medskip
\raggedright
All eight initial selections miss the annotated gold skill.
Among these trajectories, one exhibits the complete reflective recovery path:
an incorrect first answer is followed by \textsc{Replace} to the gold skill
and a correct second execution.

\end{spirecase}

\subsection{Successful Recovery Trajectory}

\begin{spirecase}{Select $\rightarrow$ Execute $\rightarrow$ Reflect $\rightarrow$ Execute}

\textbf{1. Select.}
The agent initially chooses the non-gold skill
\texttt{skill\_00387}:
\[
\texttt{<select>skill\_00387</select>}.
\]

\smallskip
\textbf{2. Execute.}
The first execution applies the standard totient-sum formula in the wrong
scope: it uses a result for numbers below a modulus when the task instead asks
for numbers below $196$ that are relatively prime to $98$.
This produces
\[
\texttt{<answer>8037</answer>},
\]
which is rejected by the verifier; the ground-truth answer is $8232$.

\smallskip
\textbf{3. Reflect.}
The reflection identifies this misuse of the formula and proposes exploiting
the period-$98$ structure of coprimality.
It then replaces the initial skill with the gold skill:
\[
\texttt{<reconfig>REPLACE skill\_00230</reconfig>}.
\]

The corresponding reflection contains:
\begin{quote}
\small
\textbf{Attribution:} execution

\textbf{Diagnosis:} the formula
$\frac{1}{2}N\varphi(N)$ was applied in the wrong context: the task sums
numbers below $196$ that are relatively prime to $98$, rather than numbers
below $98$.

\textbf{Strategy:} exploit the period of $98$, compute the sum over one
coprime residue block, and then account for the second block.
\end{quote}

\textbf{4. Execute again.}
With \texttt{skill\_00230} loaded, the second execution follows this strategy.
Since $\varphi(98)=42$, the coprime residues below $98$ sum to $2058$.
The corresponding residues in the second block sum to
\[
2058 + 98\times 42 = 6174,
\]
giving
\[
2058+6174=8232.
\]
The agent returns
\[
\texttt{<answer>8232</answer>},
\]
which is accepted by the verifier.

\end{spirecase}

\subsection{Library and Policy Updates from the Same Rollouts}

The successful switch guides a skill revision. All eight rollouts
contribute to the case card and provide a comparison for the policy update.

\begin{spirecase}{Skill-Library Update}

The agent's diagnosis concerns the calculation that produced $8037$.
The revision rule uses the observed change in selection. The agent
initially misses the annotated skill, switches to \texttt{skill\_00230},
and succeeds. This triggers the \texttt{P3\_replace\_recovery} pattern.

SPIRE adds a selection hint to the description of \texttt{skill\_00230}
and leaves its body unchanged. The hint is stored as an overlay for
future use.

\end{spirecase}

\begin{spirecase}{Case-Library Update}

The same eight-rollout group is compressed into a single case card:

\begin{center}
\begin{tabular}{@{}lc@{\qquad}lc@{}}
\toprule
Episodes & 8 & Initial gold hits & 0 \\
Final successes & 8 & Recovery successes & 1 \\
Gold-selected successes & 0 & Success rate & 1.0 \\
\bottomrule
\end{tabular}
\end{center}

All eight initial selections miss the annotated skill. The card records
these misses and the successful switch, but its successful-strategy
field remains empty. SPIRE therefore retrieves the card only for
skill selection.

The case first enters the pending buffer and is published at the next
library-update boundary, preventing it from being reused by the rollouts from
which it was constructed.

\end{spirecase}

\begin{spirecase}{Policy Update}
Only the rewards for the first execution vary across the eight rollouts
(Section~\ref{sec:credit}). Seven first attempts succeed, so the tokens
that produced $8037$ receive a negative advantage. Only $\tau_i$ reaches
reflection and the retry. Each receives a raw reward of $1$ and a
normalized advantage of zero. In this group, the switch guides the
revision of skill \texttt{00230}, while the policy learns from the
contrast between the failed first attempt and the seven successful ones.
\end{spirecase}

\begin{spirecase}{Cross-Task Reuse}

After publication, SPIRE retrieves the card for skill selection in
20 interactions on other tasks, including another TheoremQA problem
associated with \texttt{skill\_00230}.

\end{spirecase}


\clearpage
\begin{thebibliography}{27}
\setlength{\itemsep}{8pt plus 0.5pt minus 2.75pt}
\providecommand{\natexlab}[1]{#1}
\providecommand{\url}[1]{\texttt{#1}}
\expandafter\ifx\csname urlstyle\endcsname\relax
  \providecommand{\doi}[1]{doi: #1}\else
  \providecommand{\doi}{doi: \begingroup \urlstyle{rm}\Url}\fi

\bibitem[Chen et~al.(2023)Chen, Yin, Ku, Lu, Wan, Ma, Xu, Wang, and
  Xia]{chen2023theoremqa}
Wenhu Chen, Ming Yin, Max Ku, Pan Lu, Yixin Wan, Xueguang Ma, Jianyu Xu, Xinyi
  Wang, and Tony Xia.
\newblock {TheoremQA}: A theorem-driven question answering dataset.
\newblock In \emph{Proceedings of the 2023 Conference on Empirical Methods in
  Natural Language Processing}, pp.\  7889--7901. Association for Computational
  Linguistics, 2023.
\newblock \doi{10.18653/v1/2023.emnlp-main.489}.

\bibitem[Dong et~al.(2026)Dong, Wang, Gao, Chen, Guo, and Zhang]{dong2026marpo}
Wenhao Dong, Jiexiang Wang, Lirong Gao, Jinglei Chen, Sheng Guo, and Xiao-Ping Zhang.
\newblock Beyond uniform rewards: Shaping margins at decision boundaries for
  group relative policy optimization.
\newblock \emph{arXiv preprint arXiv:2612.20757}, 2026.

\bibitem[Grattafiori et~al.(2024)Grattafiori, Dubey, Jauhri,
  et~al.]{grattafiori2024llama3}
Aaron Grattafiori, Abhimanyu Dubey, Abhinav Jauhri, et~al.
\newblock The llama 3 herd of models.
\newblock \emph{arXiv preprint arXiv:2407.21783}, 2024.

\bibitem[Guo et~al.(2026)Guo, Shi, Zhang, Zhu, Zhang, and Li]{guo2026pivoarl}
Weiyang Guo, Zesheng Shi, Longhui Zhang, Zeen Zhu, Min Zhang, and Jing Li.
\newblock Agent reinforcement learning via pivotal-aware self-feedback retry,
  2026.

\bibitem[Khandekar et~al.(2024)Khandekar, Jin, Xiong, Dunn, Applebaum, Anwar,
  Sarfo-Gyamfi, Safranek, Anwar, Zhang, Gilson, Singer, Dave, Taylor, Zhang,
  Chen, and Lu]{khandekar2024medcalc}
Nikhil Khandekar, Qiao Jin, Guangzhi Xiong, Soren Dunn, Serina~S. Applebaum,
  Zain Anwar, Maame Sarfo-Gyamfi, Conrad~W. Safranek, Abid~A. Anwar, Andrew
  Zhang, Aidan Gilson, Maxwell~B. Singer, Amisha Dave, Andrew Taylor, Aidong
  Zhang, Qingyu Chen, and Zhiyong Lu.
\newblock {MedCalc-Bench}: Evaluating large language models for medical
  calculations.
\newblock In \emph{Advances in Neural Information Processing Systems},
  volume~37, 2024.

\bibitem[Li et~al.(2026)Li, Jiao, Shao, Zhang, Lu, Guo, Liu, Zhang, and
  Yu]{li2026skillgate}
Qingyao Li, Wenxiang Jiao, Shuai Shao, Kangning Zhang, Yuan Lu, Yi~Guo, Weiwen
  Liu, Weinan Zhang, and Yong Yu.
\newblock Skillgate: Training in-policy skill selection in long-horizon agents.
\newblock \emph{arXiv preprint arXiv:2608.18852}, 2026.

\bibitem[Liu et~al.(2026)Liu, Su, Xie, Zhang, Zong, Guo, Xie, Ji, Yim, Luo,
  Ren, Ruan, Li, and Song]{liu2026skillrevise}
Yuxuan Liu, Zhaochen Su, Lingyun Xie, Yuhao Zhang, Qing Zong, Jiahe Guo,
  Zhongwei Xie, Yiyan Ji, Yauwai Yim, Hongyu Luo, Xiyu Ren, Chenyu Ruan, Haoran
  Li, and Yangqiu Song.
\newblock Skillrevise: Improving llm-authored agent skills via
  trace-conditioned skill revision.
\newblock \emph{arXiv preprint arXiv:2606.01139}, 2026.

\bibitem[Madaan et~al.(2023)Madaan, Tandon, Gupta, Hallinan, Gao, Wiegreffe,
  Alon, Dziri, Prabhumoye, Yang, Gupta, Majumder, Hermann, Welleck,
  Yazdanbakhsh, and Clark]{madaan2023selfrefine}
Aman Madaan, Niket Tandon, Prakhar Gupta, Skyler Hallinan, Luyu Gao, Sarah
  Wiegreffe, Uri Alon, Nouha Dziri, Shrimai Prabhumoye, Yiming Yang, Shashank
  Gupta, Bodhisattwa~Prasad Majumder, Katherine Hermann, Sean Welleck, Amir
  Yazdanbakhsh, and Peter Clark.
\newblock Self-refine: Iterative refinement with self-feedback.
\newblock In \emph{Advances in Neural Information Processing Systems},
  volume~36, 2023.

\bibitem[Mao et~al.(2024)Mao, Kim, and Zhou]{mao2024champ}
Yujun Mao, Yoon Kim, and Yilun Zhou.
\newblock {CHAMP}: A competition-level dataset for fine-grained analyses of
  {LLM}s' mathematical reasoning capabilities.
\newblock In \emph{Findings of the Association for Computational Linguistics:
  ACL 2024}, pp.\  13256--13274. Association for Computational Linguistics,
  2024.
\newblock \doi{10.18653/v1/2024.findings-acl.785}.

\bibitem[Parmar et~al.(2024)Parmar, Patel, Varshney, Nakamura, Luo, Mashetty,
  Mitra, and Baral]{parmar2024logicbench}
Mihir Parmar, Nisarg Patel, Neeraj Varshney, Mutsumi Nakamura, Man Luo, Santosh
  Mashetty, Arindam Mitra, and Chitta Baral.
\newblock {LogicBench}: Towards systematic evaluation of logical reasoning
  ability of large language models.
\newblock In \emph{Proceedings of the 62nd Annual Meeting of the Association
  for Computational Linguistics (Volume 1: Long Papers)}, pp.\  13679--13707.
  Association for Computational Linguistics, 2024.
\newblock \doi{10.18653/v1/2024.acl-long.739}.

\bibitem[Schick et~al.(2023)Schick, Dwivedi-Yu, Dess{\`i}, Raileanu, Lomeli,
  Hambro, Zettlemoyer, Cancedda, and Scialom]{schick2023toolformer}
Timo Schick, Jane Dwivedi-Yu, Roberto Dess{\`i}, Roberta Raileanu, Maria
  Lomeli, Eric Hambro, Luke Zettlemoyer, Nicola Cancedda, and Thomas Scialom.
\newblock Toolformer: Language models can teach themselves to use tools.
\newblock In \emph{Advances in Neural Information Processing Systems},
  volume~36, pp.\  68539--68551, 2023.

\bibitem[Shao et~al.(2024)Shao, Wang, Zhu, Xu, Song, Bi, Zhang, Zhang, Li, Wu,
  and Guo]{shao2024deepseekmath}
Zhihong Shao, Peiyi Wang, Qihao Zhu, Runxin Xu, Junxiao Song, Xiao Bi, Haowei
  Zhang, Mingchuan Zhang, Y.~K. Li, Y.~Wu, and Daya Guo.
\newblock Deepseekmath: Pushing the limits of mathematical reasoning in open
  language models.
\newblock \emph{arXiv preprint arXiv:2402.03300}, 2024.
\newblock URL \url{https://arxiv.org/abs/2402.03300}.

\bibitem[Shi et~al.(2026)Shi, Chen, Lu, Miao, Liu, Gu, Cai, Wang, and
  Zhang]{shi2026skill1}
Yaorui Shi, Yuxin Chen, Zhengxi Lu, Yuchun Miao, Shugui Liu, Qi~Gu, Xunliang
  Cai, Xiang Wang, and An~Zhang.
\newblock Skill1: Unified evolution of skill-augmented agents via reinforcement
  learning.
\newblock \emph{arXiv preprint arXiv:2605.06130}, 2026.

\bibitem[Shinn et~al.(2023)Shinn, Cassano, Gopinath, Narasimhan, and
  Yao]{shinn2023reflexion}
Noah Shinn, Federico Cassano, Ashwin Gopinath, Karthik Narasimhan, and Shunyu
  Yao.
\newblock Reflexion: Language agents with verbal reinforcement learning.
\newblock In \emph{Advances in Neural Information Processing Systems},
  volume~36, 2023.

\bibitem[Su et~al.(2026)Su, Long, Ai, Tang, Wang, Tu, and Liu]{su2026sra}
Weihang Su, Jianming Long, Qingyao Ai, Yichen Tang, Changyue Wang, Yiteng Tu,
  and Yiqun Liu.
\newblock Skill retrieval augmentation for agentic ai, 2026.

\bibitem[Tan et~al.(2026)Tan, Zhang, Li, Cui, Geng, Zhang, Zhang, Chen, Wang,
  Wang, Yin, Hu, Zhang, and Bai]{tan2026skt}
Zelin Tan, Yiqun Zhang, Hao Li, Zhiyao Cui, Hejia Geng, Shao Zhang, Hangfan
  Zhang, Yang Chen, Xiaosong Wang, Lilong Wang, Zhenfei Yin, Shuyue Hu, Chen
  Zhang, and Lei Bai.
\newblock {SKT}: Skill-use training at scale via verified synthetic data
  generation, 2026.

\bibitem[Vishe et~al.(2026)Vishe, Surana, Jiang, Huang, Li, Kuang, Yu, Rossi,
  Shang, McAuley, and Wu]{vishe2026skillr1}
Yash Vishe, Rohan Surana, Xunyi Jiang, Zihan Huang, Xintong Li, Nikki~Lijing
  Kuang, Tong Yu, Ryan~A. Rossi, Jingbo Shang, Julian McAuley, and Junda Wu.
\newblock {Skill-R1}: Agent skill evolution via reinforcement learning, 2026.

\bibitem[Wang et~al.(2024)Wang, Xie, Jiang, Mandlekar, Xiao, Zhu, Fan, and
  Anandkumar]{wang2024voyager}
Guanzhi Wang, Yuqi Xie, Yunfan Jiang, Ajay Mandlekar, Chaowei Xiao, Yuke Zhu,
  Linxi Fan, and Anima Anandkumar.
\newblock Voyager: An open-ended embodied agent with large language models.
\newblock \emph{Transactions on Machine Learning Research}, 2024.

\bibitem[Wang et~al.(2026{\natexlab{a}})Wang, Yan, Wang, Tian, Mishra, Xu,
  Gandhi, Xu, and Cheong]{wang2026sage}
Jiongxiao Wang, Qiaojing Yan, Yawei Wang, Yijun Tian, Soumya~Smruti Mishra,
  Zhichao Xu, Megha Gandhi, Panpan Xu, and Lin~Lee Cheong.
\newblock Reinforcement learning for self-improving agent with skill library.
\newblock In \emph{Proceedings of the 64th Annual Meeting of the Association
  for Computational Linguistics (Volume 1: Long Papers)}, pp.\  1529--1550.
  Association for Computational Linguistics, 2026{\natexlab{a}}.
\newblock \doi{10.18653/v1/2026.acl-long.69}.

\bibitem[Wang et~al.(2026{\natexlab{b}})Wang, Wen, Ji, Qiao, and
  Sun]{wang2026r3skill}
Zifei Wang, Wei Wen, Qiang Ji, Ruizhi Qiao, and Xing Sun.
\newblock Skill is not document: A query-conditional benchmark and two-stage
  retriever for llm agent skill routing, 2026{\natexlab{b}}.

\bibitem[Wang et~al.(2025)Wang, Mao, Fried, and Neubig]{wang2025awm}
Zora~Zhiruo Wang, Jiayuan Mao, Daniel Fried, and Graham Neubig.
\newblock Agent workflow memory.
\newblock In \emph{Proceedings of the 42nd International Conference on Machine
  Learning}, volume 267 of \emph{Proceedings of Machine Learning Research},
  pp.\  63897--63911. PMLR, 2025.

\bibitem[Xia et~al.(2026)Xia, Chen, Wang, Liu, Zeng, Wang, Han, Zhou, Zhao,
  Chen, Zheng, Xie, and Yao]{xia2026skillrl}
Peng Xia, Jianwen Chen, Hanyang Wang, Jiaqi Liu, Kaide Zeng, Yu~Wang, Siwei
  Han, Yiyang Zhou, Xujiang Zhao, Haifeng Chen, Zeyu Zheng, Cihang Xie, and
  Huaxiu Yao.
\newblock Skillrl: Evolving agents via recursive skill-augmented reinforcement
  learning.
\newblock \emph{arXiv preprint arXiv:2602.08234}, 2026.

\bibitem[Yang et~al.(2024)Yang, Yang, Zhang, Hui, Zheng, Yu, Li, Liu, Huang,
  Wei, et~al.]{yang2024qwen25}
An~Yang, Baosong Yang, Beichen Zhang, Binyuan Hui, Bo~Zheng, Bowen Yu,
  Chengyuan Li, Dayiheng Liu, Fei Huang, Haoran Wei, et~al.
\newblock Qwen2.5 technical report.
\newblock \emph{arXiv preprint arXiv:2412.15115}, 2024.

\bibitem[Yang et~al.(2025)Yang, Li, Yang, Zhang, Hui, Zheng, Yu, Gao, Huang,
  Lv, Zheng, Liu, Zhou, Huang, Hu, Ge, Wei, Lin, Tang, Yang, Tu, Zhang, Yang,
  Yang, Zhou, Zhou, Lin, Dang, Bao, Yang, Yu, Deng, Li, Xue, Li, Zhang, Wang,
  Zhu, Men, Gao, Liu, Luo, Li, Tang, Yin, Ren, Wang, Zhang, Ren, Fan, Su,
  Zhang, Zhang, Wan, Liu, Wang, Cui, Zhang, Zhou, and Qiu]{yang2025qwen3}
An~Yang, Anfeng Li, Baosong Yang, Beichen Zhang, Binyuan Hui, Bo~Zheng, Bowen
  Yu, Chang Gao, Chengen Huang, Chenxu Lv, Chujie Zheng, Dayiheng Liu, Fan
  Zhou, Fei Huang, Feng Hu, Hao Ge, Haoran Wei, Huan Lin, Jialong Tang, Jian
  Yang, Jianhong Tu, Jianwei Zhang, Jianxin Yang, Jiaxi Yang, Jing Zhou,
  Jingren Zhou, Junyang Lin, Kai Dang, Keqin Bao, Kexin Yang, Le~Yu, Lianghao
  Deng, Mei Li, Mingfeng Xue, Mingze Li, Pei Zhang, Peng Wang, Qin Zhu, Rui
  Men, Ruize Gao, Shixuan Liu, Shuang Luo, Tianhao Li, Tianyi Tang, Wenbiao
  Yin, Xingzhang Ren, Xinyu Wang, Xinyu Zhang, Xuancheng Ren, Yang Fan, Yang
  Su, Yichang Zhang, Yinger Zhang, Yu~Wan, Yuqiong Liu, Zekun Wang, Zeyu Cui,
  Zhenru Zhang, Zhipeng Zhou, and Zihan Qiu.
\newblock Qwen3 technical report.
\newblock \emph{arXiv preprint arXiv:2505.09388}, 2025.

\bibitem[Yao et~al.(2023)Yao, Zhao, Yu, Du, Shafran, Narasimhan, and
  Cao]{yao2023react}
Shunyu Yao, Jeffrey Zhao, Dian Yu, Nan Du, Izhak Shafran, Karthik~R.
  Narasimhan, and Yuan Cao.
\newblock {ReAct}: Synergizing reasoning and acting in language models.
\newblock In \emph{International Conference on Learning Representations}, 2023.

\bibitem[Zhao et~al.(2024)Zhao, Huang, Xu, Lin, Liu, and Huang]{zhao2024expel}
Andrew Zhao, Daniel Huang, Quentin Xu, Matthieu Lin, Yong-Jin Liu, and Gao
  Huang.
\newblock Expel: Llm agents are experiential learners.
\newblock In \emph{Proceedings of the AAAI Conference on Artificial
  Intelligence}, volume~38, pp.\  19632--19642, 2024.
\newblock \doi{10.1609/aaai.v38i17.29936}.

\bibitem[Zhuo et~al.(2024)Zhuo, Vu, Chim, Hu, Yu, Widyasari, Yusuf, Zhan, He,
  Paul, Brunner, Gong, Hoang, Zebaze, Hong, Li, Kaddour, Xu, Zhang, Yadav,
  Jain, Gu, Cheng, Liu, Liu, Wang, Lo, Hui, Muennighoff, Fried, Du, de~Vries,
  and von Werra]{zhuo2024bigcodebench}
Terry~Yue Zhuo, Minh~Chien Vu, Jenny Chim, Han Hu, Wenhao Yu, Ratnadira
  Widyasari, Imam Nur~Bani Yusuf, Haolan Zhan, Junda He, Indraneil Paul, Simon
  Brunner, Chen Gong, Thong Hoang, Armel~Randy Zebaze, Xiaoheng Hong, Wen-Ding
  Li, Jean Kaddour, Ming Xu, Zhihan Zhang, Prateek Yadav, Naman Jain, Alex Gu,
  Zhoujun Cheng, Jiawei Liu, Qian Liu, Zijian Wang, David Lo, Binyuan Hui,
  Niklas Muennighoff, Daniel Fried, Xiaoning Du, Harm de~Vries, and Leandro von
  Werra.
\newblock {BigCodeBench}: Benchmarking code generation with diverse function
  calls and complex instructions, 2024.

\end{thebibliography}
\end{document}